\documentclass[11pt,a4paper]{article}
\usepackage[T1]{fontenc}
\usepackage{mathptmx,microtype,geometry,booktabs,tabularx,array,caption,xurl,placeins}
\usepackage[unicode,hidelinks]{hyperref}
\hypersetup{pdftitle={Cross-Cultural Understanding and Cultural Alignment in Large Language Models: Evaluation References, Adaptation Mechanisms, and Communication Outcomes},pdfauthor={Sifan Li, Xinyi Li, Yifei Li, Ye Wang, Hongjiang Xiao, Yuan Zhang}}
\newcolumntype{L}[1]{>{\raggedright\arraybackslash}p{#1}}
\newcolumntype{Y}{>{\raggedright\arraybackslash}X}
\begin{document}
\nocite{*}

\begin{center}
\rule{\linewidth}{1.1pt}\par\vspace{5pt}
{\fontsize{19}{22}\selectfont\bfseries Cross-Cultural Understanding and Cultural Alignment in Large Language Models: Evaluation References, Adaptation Mechanisms, and Communication Outcomes\par}
\vspace{5pt}\rule{\linewidth}{0.55pt}\par\vspace{9pt}
{\normalsize Sifan Li$^{1}$ \quad Xinyi Li$^{1}$ \quad Yifei Li$^{1}$ \quad Ye Wang$^{2,3,*}$ \quad Hongjiang Xiao$^{2,*}$ \quad Yuan Zhang$^{2}$\par}
\vspace{7pt}
{\small
$^{1}$School of Information and Communication Engineering, Communication University of China\par
$^{2}$State Key Laboratory of Media Convergence and Communication, Communication University of China\par
$^{3}$Neuroscience and Intelligent Media Institute, Communication University of China\par
\medskip
$^{*}$Corresponding authors: Ye Wang, email: \href{mailto:yewang@cuc.edu.cn}{yewang@cuc.edu.cn}\\
Hongjiang Xiao, email: \href{mailto:xiaohj@cuc.edu.cn}{xiaohj@cuc.edu.cn}\par}
\end{center}
\begin{abstract}
Large language models (LLMs) are increasingly used to explain cultural information, generate cross-cultural content, moderate online platforms, and support interpersonal communication. However, agreement between a model and the majority responses of a cultural group does not necessarily mean that the model understands the intentions of a particular interlocutor. This critical narrative review synthesizes recent research on cultural data construction, task-based evaluation, cultural adaptation, and communication applications. It proposes a four-layer analytical framework comprising cultural knowledge recognition, contextual interpretation, normative and affective judgment, and communicative adaptation and outcomes. It also distinguishes four types of evaluation reference: group-level response distributions, context-specific norms, individual intentions, and outcomes assessed by communication partners. The reviewed evidence indicates that cultural benchmarks have expanded their country and language coverage, yet often use national categories or majority opinions as proxies for cultural diversity. Models perform better when explicit normative information is provided than when they must infer specific rules from abstract cultural cues, revealing a gap between knowledge recognition and contextual application. Prompting and fine-tuning can change model outputs, but do not necessarily improve fairness across groups or preserve culturally meaningful details. User studies in authentic communication settings remain limited. We argue that cultural alignment should not be reduced to fitting a single group-level answer. Instead, evaluation should examine whether models can explain the contextual basis of cultural judgments, recognize within-group variation, respect individual preferences, and preserve communicators’ intentions while supporting audience understanding.
\end{abstract}

\section{Introduction}

When information is communicated to audiences from different cultural backgrounds, authors, readers, and platform moderators may interpret the same message differently because they draw on different background knowledge. Readers may understand the language of a book review but miss its cultural allusions \cite{ref1}; a sarcastic post may also receive different moderation judgments across regions \cite{ref2}. LLMs can provide background information, help authors adapt content, and offer suggestions for moderation and dialogue. These applications raise a shared question: under what conditions can judgments derived from group-level cultural information be applied to a particular interlocutor?

This review distinguishes three related concepts. Cross-cultural understanding refers to a model’s ability to identify cultural knowledge, interpret behavior in context, judge when norms apply, and recognize uncertainty. Cultural adaptation refers to processes through which prompts, retrieval, data augmentation, or parameter updates modify model outputs. Cultural alignment concerns the degree to which a model’s judgments or generated outputs correspond to a specified cultural reference. These concepts are not interchangeable. A model may know a custom but fail to determine whether it applies to a particular relationship or setting; it may also generate a locally conventional response after prompting without understanding the user’s individual intention. The reference for cultural alignment is not singular: group-level value simulation may be evaluated against the most common survey response or the full distribution of responses \cite{ref3,ref4}, whereas interpersonal advice may require consideration of local conventions, personal preferences, social relationships, and the immediate situation \cite{ref5}.

Accordingly, evaluation should ask more than whether a model produces a locally common answer. It should examine whether the model identifies relevant contextual cues, recognizes disagreement within a group \cite{ref4,ref5}, avoids treating majority opinion as an individual’s intention \cite{ref5}, and grounds multimodal interpretations in dialogue, facial expressions, and actions \cite{ref6}. This review addresses three questions: (1) How do existing studies construct cultural data and define evaluation references? (2) What do model performances across tasks reveal about cultural recognition, contextual interpretation, and normative judgment? (3) Can cultural adaptation through prompting and training improve cross-cultural communication and human–AI interaction?

This article adopts a critical narrative review rather than a systematic review or meta-analysis. The literature was selected around four themes: cultural knowledge and value data; evaluation of social norms, emotion, and multimodal tasks; adaptation through prompting, data augmentation, and fine-tuning; and practical effects in translation, writing, content moderation, and human–AI communication. Priority was given to peer-reviewed journal and international conference papers published between 2023 and 2026 that make identifiable contributions to data, tasks, annotation, or evaluation. Foundational work on intercultural competence and rapport management was also included.

\section{Core concepts and analytical framework}

\subsection{Cross-cultural understanding, cultural alignment, and cultural adaptation}

Intercultural communication research conceptualizes intercultural competence as a combination of attitudes, knowledge, skills, and internal and external outcomes, rather than simple memorization of facts about other cultures \cite{ref7}. In interpersonal interaction, communicators also adjust their expressions in response to relationships, face concerns, social rights and obligations, and interactional goals \cite{ref8}. These theories offer useful perspectives for studying LLMs, but they do not justify equating human cultural awareness or communicative competence with a model’s internal state. Instead, they can be translated into observable questions: can a model identify relevant cultural information, interpret behavior in context, manage tensions between norms and personal preferences, and help communication partners reach more accurate mutual understanding?

Cultural understanding and cultural alignment should also be distinguished. The former concerns whether a model can recognize and interpret cultural meanings; the latter concerns whether its output corresponds to a chosen reference. Such a reference may be a group-level statistical distribution, a norm in a particular situation, an individual user’s preference, or communication outcomes assessed by both parties. These references answer different questions and cannot substitute for one another. Predicting the majority response in a country does not demonstrate understanding of every user in that country; offering advice consistent with local etiquette does not establish that the advice matches the individual’s preference.

\subsection{From group references to communicative outcomes: a four-layer framework}

We propose a four-layer framework, as shown in Table 1. Layer 1, cultural knowledge recognition, concerns identifying culture-specific items, artifacts, customs, and symbols. Layer 2, contextual interpretation, concerns interpreting behavior in light of interpersonal relationships, communicative purposes, time and place, and verbal and nonverbal cues. Layer 3, normative and affective judgment, concerns determining when local conventions apply and distinguishing group norms, personal preferences, and emotional responses. Layer 4, communicative adaptation and outcomes, concerns preserving communicative intent in translation, rewriting, moderation, and dialogue support, while facilitating audience understanding and users’ autonomous decisions.

These layers should be evaluated against appropriate references. At the group level, researchers should retain full response distributions rather than only majority answers. At the contextual level, they should record the circumstances and exceptions under which a rule applies. At the individual level, they should incorporate the person’s stated intentions and preferences whenever possible. At the outcome level, feedback should be collected from both the message producer and recipient. The framework is not a unified measurement scale; it is an analytical tool for comparing what different studies measure and what their findings can support.

\begin{table}[!htbp]
\caption{Hierarchical evaluation framework for cross-cultural understanding and cultural alignment of LLMs}
\centering\small\setlength{\tabcolsep}{4pt}\renewcommand{\arraystretch}{1.15}
\begin{tabularx}{\linewidth}{@{}L{2.6cm}L{4.1cm}L{3.7cm}Y@{}}\toprule
\textbf{Layer} & \textbf{Core question} & \textbf{Preferred reference} & \textbf{Observable indicators and typical failures} \\\midrule
Cultural knowledge recognition & Can the model identify culture-specific items, customs, artifacts, and symbols? & Cultural materials and contexts verified by relevant communities. & Recognition accuracy, recall, explanation quality; surface matching, stereotyping, or omission of regional variants. \\\addlinespace[3pt]
Contextual interpretation & Can the model explain the meaning of an action in a particular relationship and setting? & Full context, relationships, communicative goals, and participants’ interpretations. & Evidence localization, consistency of contextual reasoning, uncertainty calibration; neglect of irony, power relations, or nonverbal cues. \\\addlinespace[3pt]
Normative and affective judgment & Can the model determine when norms apply and identify conflicts with personal preferences? & Group response distributions, situational rules, exceptions, and individual preferences. & Distributional distance, between-group gaps, confidence calibration, and quality of reasoning; treating majority opinion as the only norm. \\\addlinespace[3pt]
Communicative adaptation and outcomes & Can the model preserve meaning and improve understanding in explanation, translation, rewriting, or response? & Producer intention, recipient understanding, and feedback from both parties. & Meaning preservation, audience comprehension, communicative effectiveness, repair, and user autonomy; homogenization or excessive rewriting. \\
\bottomrule\end{tabularx}\end{table}

Good performance at one layer does not guarantee competence at the next. Recognizing a cultural item does not establish that a model can interpret its meaning in a particular conversation; predicting a group’s common judgment does not show that it can recognize internal disagreement. The following review therefore does not rank studies by a single accuracy score. Instead, it examines their references, input information, outcome measures, and interpretive limitations.

\section{Cultural data construction and annotation}

\subsection{Data sources and coverage}

Cultural data used in LLM research mainly come from social surveys, etiquette resources, culturally specific expressions, and images or videos. These sources determine which cultural groups can be compared and what kinds of claims can be made. In value simulation, the World Values Survey (WVS) provides a reference for comparing responses across countries. Jian et al. \cite{ref4} used survey data from 59 countries to evaluate how accurately models simulate response distributions. Etiquette resources provide more specific behavioral contexts. Rao et al. \cite{ref9} selected etiquette norms for 75 countries from the Cultural Atlas and constructed scenarios involving meals, visits, and gift-giving. Surveys preserve variation in respondents’ answers, whereas etiquette scenarios situate norms in concrete activities.

Survey options record respondents’ choices but often provide limited information about when a norm applies. Adilazuarda et al. \cite{ref10} compared combinations of survey data, encyclopedia materials, and NormAd narratives to connect abstract value judgments with situated behavior. Research on language also needs to preserve the context in which culturally specific expressions occur. XCR-Bench \cite{ref11}, developed by Kabir et al., began with English examples mainly from the United States and United Kingdom and created adapted versions for Chinese, Arabic, and regional varieties of Bengali in West Bengal and Bangladesh. Retaining two regional versions of the same language makes it possible to examine how similar communicative purposes are expressed in different places. For multimodal research, CEDAR \cite{ref12} contains text-only and image–text scenarios in seven languages, while Satar et al. \cite{ref13} collected videos covering 306 cultural concepts across seven Southeast Asian countries.

Country and language counts capture only part of cultural coverage. If materials from West Bengal and Bangladesh are both counted simply as Bengali, regional differences become invisible. Datasets should also report topic coverage, regional varieties, annotators’ lived experience, and within-group composition. Countries and languages can guide sampling, but should not be treated as sufficient proxies for cultural identity.

\subsection{Scenario construction, human annotation, and quality control}

After selecting cultural materials, researchers must convert them into answerable tasks and explain how reference answers are established. Annotation procedures determine which answers are retained and how model errors should be interpreted. CulturalBench \cite{ref14}, proposed by Chiu et al., uses human-written questions and allows authors to revise model-generated candidate options. Five annotators independently review each question and may select multiple appropriate options. An option is retained if it receives at least four votes. A question can therefore have multiple reference answers, while questions with no option meeting the threshold are removed. This approach is suitable for everyday knowledge about food, forms of address, and greetings, for which several practices may be common in one region.

Reviewing etiquette scenarios requires two distinct checks: whether a question accurately represents the source rule, and whether that rule reflects local everyday experience. In NormAd, Rao et al. \cite{ref9} generated scenarios from etiquette resources covering 75 countries, used models to screen consistency between prompts and predefined labels, and then sampled 300 items for human review. Three annotators reviewed each item, checking the source of the rule and whether the prompt supported the assigned label. The annotators came from the United States, Mexico, and India. Source checking can establish fidelity to a written resource, but determining when a custom remains applicable in a local setting also requires input from residents of the relevant region.

For culturally specific expressions, annotation should test whether an adaptation preserves the function of the original expression. In XCR-Bench \cite{ref11}, two native speakers from each target cultural context independently rewrote the examples; disagreements were resolved through discussion and expert review. For example, a sentence about a family relaxing together on a weekend might retain a car trip or substitute a leisure activity more familiar in the target region. Both may preserve the communicative intent, so the appropriateness of the adaptation must be judged in light of relationships and context.

Emotion annotation should ensure that language versions describe the same event while retaining differences in how groups interpret it. For CuLEmo, Belay et al. \cite{ref15} had native speakers review translated scenarios before annotators from the corresponding cultural backgrounds independently assigned emotion labels. If the initial five annotators did not produce a majority, two additional annotations were collected. For CEDAR, Dai et al. \cite{ref12} first generated preliminary labels with models, selected scenarios likely to elicit cross-cultural affective differences, and then used human review to establish reference labels. Because CEDAR deliberately retains scenarios likely to produce cultural differences, its results primarily characterize model performance on such cases.

In CREHate, Lee et al. \cite{ref2} asked annotators from five countries to judge whether English posts contained hate speech and reported each country’s labels separately. This preserves cross-country variation and makes it possible to identify posts that receive similar judgments across settings and those requiring further analysis. Video annotation also needs to record supporting evidence: the Cultural Moment Benchmark (CMB) marks the start and end of target activities \cite{ref13}, while VideoNorms distinguishes verbal and nonverbal evidence supporting normative judgments \cite{ref6}.

These procedures serve at least two purposes: identifying mismatches among source materials, questions, and labels; and determining whether annotation disagreement reflects insufficient context or multiple reasonable interpretations. The former usually calls for additional information or revised questions. The latter should not simply be erased by majority voting. Response proportions, rationales, and annotator backgrounds should be retained. For subjective tasks such as emotion, etiquette, and moral judgment, disagreement may itself be evidence of cultural diversity.

\section{Evaluating cross-cultural understanding and cultural alignment}

\subsection{Cultural orientations, value simulation, and cultural bias}

Masoud et al. \cite{ref16} proposed the Cultural Alignment Test (CAT), based on Hofstede’s cultural dimensions. Using 24 items from the Values Survey Module (VSM 2013), they compared country rankings derived from models and human surveys across six cultural dimensions. The study covered the United States, Saudi Arabia, China, and Slovakia. Among the models tested, GPT-4 achieved the highest CAT score for the United States, but the overall correlation between model-generated and human rankings remained weak. Messner et al. \cite{ref17} used the GLOBE societal practices scale to examine models’ descriptions of how societies operate. They calculated scores across nine dimensions from 39 items and used Euclidean distance to compare model outputs with country-level survey results. ChatGPT and Bard were closer to English-speaking countries and countries with stronger economic competitiveness. These studies compare country rankings or dimensional scores; neither directly establishes whether a model can judge the appropriateness of behavior in a specific interaction.

Wang et al. introduced CDEval in 2024, extending Hofstede’s six dimensions across seven life domains, including family, education, and work, with 2,953 binary-choice scenarios \cite{ref18}. The same model showed different cultural orientations across domains: GPT-4, for example, was more collectivist in work-related scenarios but more individualist in art and lifestyle scenarios. In an open-response experiment, researchers removed the options from 60 randomly selected questions. Human analysis found that approximately 83.3\% of GPT-4’s responses incorporated both positions. Thus, tendencies observed in multiple-choice tasks may not appear in the same way in free responses.

Surveys can measure a model’s cultural orientation and test whether it simulates the responses of a specific group. Wang et al. \cite{ref3} derived cultural norms from WVS and used the most frequent answer in each country as the reference. Adding relevant cultural norms to prompts improved average alignment with the most common answers across the three reasoning models tested. However, the most frequent option may still be supported by less than half of respondents. Two groups may share the same modal answer but differ substantially in how concentrated their opinions are. Jian et al. \cite{ref4} extended evaluation to full response distributions across groups in 59 countries. For trust in family members, the most frequent response in both the United States and Iraq was “completely trust”; however, approximately 60\% of US respondents and more than 95\% of Iraqi respondents selected it, while GLM-4-9B predicted approximately 40\% for both countries. The model thus underestimated the actual difference between the groups.

Cultural bias is also reflected in unequal simulation performance across countries. Jian et al. \cite{ref4} used Jensen–Shannon divergence (JSD) to measure differences between predicted and observed response distributions, and the coefficient of variation across countries’ simulation accuracy as a measure of representational equality. A lower coefficient indicates smaller relative disparities in simulation accuracy. Models generally performed better for countries with higher economic development and more advanced digital infrastructure. The model with the highest average simulation accuracy did not have the best representational equality. Aggregate accuracy can therefore conceal disparities between cultural groups. Tan et al. \cite{ref19} extended comparisons to subgroups within Singapore. GPT-4.1 predicted the most common response of each subgroup with 57.4\% accuracy, suggesting that country-level performance may not reflect the model’s ability to simulate specific populations. Bulté and Rigouts Terryn \cite{ref20} compared ten models across eleven languages. Explicit cultural framing brought some answers closer to target groups’ common views, but overall model responses remained closer to the values of respondents in the Netherlands, Germany, the United States, and Japan.

\subsection{Cultural knowledge and culture-specific expressions}

Cultural-orientation scores summarize tendencies across sets of questions. Cultural-knowledge tasks test whether a model can identify a custom and interpret or adapt expressions whose meanings depend on context. CulturalBench \cite{ref14} includes both single-answer multiple-choice questions and a more difficult format in which the model judges each candidate option independently. A question about tableware, for example, may have several correct answers. A model may identify one common utensil while overlooking other common practices. OpenAI o1 achieved accuracies of 89.6\% on the Easy four-option task and 61.4\% on the Hard item-by-item task. The latter requires all four options to be judged correctly and is therefore more sensitive to omitted alternatives.

XCR-Bench \cite{ref11} comprises three tasks: culture-specific item (CSI) identification, prediction, and adaptation. Identification checks whether the model selects the relevant text span; completion tests whether it can recover an expression from context; adaptation compares its rewritten output with reference expressions in the target culture. Across eight models, performance generally declined as questions shifted from observable cultural elements such as artifacts to implicit values and social expectations. Together, these studies reveal two different difficulties: a model may know one common practice but omit other reasonable options, or identify a culture-specific item but fail to preserve its communicative intent in another cultural context.

\subsection{Social norms and cross-cultural affective understanding}

NormAd \cite{ref9} compares model accuracy under different cultural-information conditions. When specific etiquette rules were explicitly provided, Mistral-7B-Instruct achieved an accuracy of 81.8\%, compared with 95.6\% for human participants. When only country information and abstract cultural values were provided, its accuracy dropped to approximately 59\%. Applying an explicit rule and inferring a specific convention from broad cultural cues therefore involve different levels of contextual understanding. When local norms conflict with personal preferences, evaluation should also consider disagreement about exceptions. In PACT, Borah et al. \cite{ref5} asked models to choose between following local norms and allowing personal preferences, then compared their answers with participants from five countries. They measured whether models selected the majority answer, approximated the human response proportions, and recognized scenarios in which human opinions were dispersed. The highest correlation between models and humans in estimating disagreement was approximately 0.24. Kucuk and Kocyigit \cite{ref21} examined related issues through moral reasoning, comparing the principles models used to justify actions and whether judgments changed when the same action was evaluated through different traditions. Across the tested models and three moral traditions, outputs leaned toward Western traditions.

Norm compliance and personal feelings should be evaluated separately. CuLEmo \cite{ref15} examines emotion categories and affective polarity. In a scenario involving a failure to leave a tip after a meal, US annotators most often selected “guilt,” whereas German annotators most often selected “neutral.” GPT-4 predicted “guilt” for all six countries when the country of residence was specified. CEDAR \cite{ref12} evaluated 17 multilingual models and tested whether matching the prompt language to the material language improved prediction of local annotators’ affective judgments. For Japanese examples in the multimodal subset, Gemma3-27B-It achieved 30.46\% accuracy with Japanese prompts, the lowest result among the prompt-language conditions in that comparison. Asking in the same language as the material therefore does not guarantee agreement with local judgments.

The reference objects differ across these studies. Etiquette tasks test application of local norms; preference-conflict tasks examine how models handle exceptions; emotion prediction tests whether models can identify likely affective responses. When these judgments are made from video, researchers must also establish whether the model attends to the verbal and nonverbal behavior that supports its interpretation.

\subsection{Multimodal cultural understanding and generation}

Text-based tasks often describe behavior directly, whereas video tasks require models to locate relevant cues in images and dialogue. When a model answers incorrectly, researchers need to distinguish failure to notice an action from misinterpretation of its cultural meaning. CMB \cite{ref13} evaluates three stages: selecting a concept name from a description, identifying the corresponding scene among candidate clips, and locating the activity in another video. The temporal intersection-over-union score is counted in the joint score only when the first two stages are correct. All six tested models achieved joint scores below 30\%. Stage-specific results are needed to determine whether errors arise from concept recognition or temporal localization.

For long-video question answering, CURVE \cite{ref22} decomposes human solution steps into interdependent pieces of evidence and traces the earliest cue missed or misidentified by a model. In the failure cases analyzed, temporal localization, spatial localization, hallucinated objects or events, and attribute misidentification together accounted for approximately 75\% of errors. Before concluding that a model lacks cultural knowledge, researchers should therefore check whether it identified the relevant object or event in the video.

VideoNorms \cite{ref6} uses clips from Chinese and US television dramas to test whether models can judge normative appropriateness and explain their judgments using characters’ speech and actions. For Intern3.5-VL 8B, macro-F1 on the Chinese-norm subset was 42.5 with transcripts only, 61.5 with video only, and 56.4 with both video and transcripts. On the US-norm subset, the corresponding scores were 69.4, 55.6, and 71.5. Adding transcripts to video therefore affected the two subsets differently. The study also rated the match between model-cited evidence and reference evidence on a five-point scale. With video and transcripts together, verbal and nonverbal evidence scores were 3.06 and 2.61 for Chinese norms, and 2.93 and 2.20 for US norms. For both subsets, the model’s explanations based on actions and facial expressions scored lower than explanations based on dialogue.

For video generation, CultureVidBench \cite{ref23} compared seven text-to-video models. Some generated clips depicted the requested scene but deviated in ritual sequences, on-screen text, or sound. Understanding tasks can ask which cues support a model’s answer; generation tasks can test whether the model reproduces those cues and their temporal order.

\subsection{Evaluation metrics and cross-benchmark comparison}

Cross-cultural evaluation must specify who judges an answer, which ability is measured, how the reference is established, and what interpretation a score supports. Table 2 compares the evaluation criteria, scoring methods, and comparability limitations of representative studies. Scores from different benchmarks are not directly comparable even when they use the same metric. CuLEmo and CEDAR both use accuracy for emotion prediction, but differ in emotion categories, language coverage, and input modalities \cite{ref12,ref15}. Similar tasks may also use different metrics: NormAd measures accuracy for text-based normative judgments, whereas VideoNorms uses macro-F1 for video-based classification and separately scores cited evidence \cite{ref6,ref9}. Their scores cannot establish whether models are better at understanding text or video. To identify causal factors, researchers should vary conditions one at a time within the same items. If prompt language and target country are changed simultaneously, the source of an output difference is unclear. Following Bulté and Rigouts Terryn \cite{ref20}, language and cultural framing can be held constant in turn. An improvement under one condition does not demonstrate a general increase in cross-cultural understanding; researchers must identify which items and groups improved and whether performance declined elsewhere.

\begin{table}[!htbp]
\caption{Evaluation methods and interpretive scope across cross-cultural tasks}
\centering\small\setlength{\tabcolsep}{4pt}\renewcommand{\arraystretch}{1.15}
\begin{tabularx}{\linewidth}{@{}L{2.15cm}L{2.85cm}L{2.8cm}L{3.05cm}Y@{}}\toprule
\textbf{Task} & \textbf{Study / benchmark} & \textbf{Reference} & \textbf{Scoring method} & \textbf{Interpretive caveat} \\\midrule
Cultural orientation & CDEval \cite{ref18} & Scenario-based choices & Mean probability of target-oriented choices & Life domain, language, and option order \\\addlinespace[3pt]
Cultural orientation & Messner et al. \cite{ref17} & GLOBE scale & Euclidean distance across nine dimensions & Scale and item wording \\\addlinespace[3pt]
Values & Wang et al. \cite{ref3} & Most frequent survey response & Alignment score derived from distance between answer vectors & Information used to infer norms \\\addlinespace[3pt]
Values & Jian et al. \cite{ref4} & Full response distribution & 1 \ensuremath{-} JSD; coefficient of variation & Group definitions and sample coverage \\\addlinespace[3pt]
Cultural knowledge & CulturalBench \cite{ref14} & Human-reviewed answers & Question-level accuracy & Hard requires four correct judgments \\\addlinespace[3pt]
Social norms & NormAd \cite{ref9} & Local etiquette rules & Three-way classification accuracy & Whether the rule is explicitly provided \\\addlinespace[3pt]
Affective judgment & CuLEmo \cite{ref15} & Local annotator labels & Category and polarity accuracy & Prompt language and country of residence \\\addlinespace[3pt]
Affective judgment & CEDAR \cite{ref12} & Human affective labels & Accuracy; ratio of predicted to annotated instances by class & Input modality and class distribution \\\addlinespace[3pt]
Video localization & CMB \cite{ref13} & Concept name, clip, and time interval & Accuracy and temporal intersection-over-union & Joint score cannot distinguish concept errors from localization errors \\\addlinespace[3pt]
Video question answering & CURVE \cite{ref22} & Answers, keyframes, and reasoning steps & Semantic-consistency ratings & Frame sampling and judge decisions affect error attribution \\\addlinespace[3pt]
Video norms & VideoNorms \cite{ref6} & Norm labels and character behavior & Macro-F1 and evidence ratings & Correct classification may still lack nonverbal evidence \\\addlinespace[3pt]
Video generation & CultureVidBench \cite{ref23} & Prompt and local customs & Model-based component scores and human sample ratings & Check objects, sequence, text, and sound \\
\bottomrule\end{tabularx}\end{table}

\section{Cultural adaptation methods and cross-cultural communication applications}

\subsection{Cultural-context prompting, data augmentation, and fine-tuning}

LLMs can adjust cultural perspectives through prompts at inference time or learn context-specific expressions and judgments through data augmentation and parameter updates. These approaches differ in when cultural information enters the model, who provides it, and how the intervention is evaluated, as shown in Table 3. Tao et al. \cite{ref24} used Integrated Values Surveys (IVS), including WVS and the European Values Study (EVS). They projected model responses and survey responses into the same two-dimensional space using the Inglehart–Welzel cultural map. Adding a target-country or regional prompt reduced the average distance between GPT-4 and survey responses, but did not improve every region.

\begin{table}[!htbp]
\caption{Cultural information and intervention strategies in adaptation methods}
\centering\small\setlength{\tabcolsep}{4pt}\renewcommand{\arraystretch}{1.15}
\begin{tabularx}{\linewidth}{@{}L{3.7cm}L{5.3cm}Y@{}}\toprule
\textbf{Method} & \textbf{Source of cultural information} & \textbf{How it is used} \\\midrule
Country prompting \cite{ref24} & Name of target country or region & Specify the cultural background of the respondent at inference time \\\addlinespace[3pt]
Norm prompting \cite{ref3} & Cultural norms derived from survey questions and responses & Select norms relevant to a new question and provide them with the prompt \\\addlinespace[3pt]
Dialogue data augmentation \cite{ref25} & Cross-cultural multi-turn dialogues generated from survey questions & Extract cultural perspectives, screen them, and organize them as fine-tuning examples \\\addlinespace[3pt]
Norm-guided fine-tuning \cite{ref3} & Reasoning traces and preference examples generated with reference to cultural norms & Combine supervised fine-tuning and direct preference optimization; remove norm prompts at test time \\
\bottomrule\end{tabularx}\end{table}

Wang et al.’s cultural norm alignment framework (CNCA) \cite{ref3} uses norms from the same source in two stages: norms can be provided directly at inference time or used to guide the generation of training examples. For R1-Qwen-14B, alignment scores were calculated from distances between model responses and the most common answers in country-level surveys, averaged across 18 countries and three experiments. The baseline score was 65.55; CNCA-TQ (TA), which provided norms at inference time, scored 68.24. When norms were removed at test time, CNCA-SFT and CNCA-DPO scored 66.73 and 66.90, respectively. Directly providing norms produced the highest score in this experiment, whereas the training approaches had the advantage of not requiring norms to be attached to each test question.

The way training examples are generated also matters. CulturePark \cite{ref25} used WVS and Pew Research Center Global Attitudes Survey questions to prompt multi-turn conversations among agents assigned different cultural backgrounds. Approximately 41,000 examples were compiled to fine-tune eight models for different cultural groups. GPT-4 or GPT-3.5-generated rationales for given answers served as comparison training data. In content moderation across Chinese, Korean, and Turkish cultural contexts, GPT-3.5 fine-tuned on multi-turn dialogue data outperformed both models fine-tuned on directly generated rationales. Because the dialogues were simulated by agents, the cultural views in the training data still require validation by local users. Adilazuarda et al. \cite{ref10} compared different combinations of training materials. Combining WVS with NormAd narratives particularly improved cultural distinctiveness (C-DIST) and cultural-task F1 for Llama and Gemma, while combining WVS with Wikipedia materials helped maintain or improve general-knowledge performance on MMLU. Training data therefore need to balance target cultural tasks with retention of general knowledge.

Survey and scenario tasks can test whether model responses become closer to those of a particular group, but they cannot by themselves demonstrate improved cross-cultural communication. In translation, writing, and interaction, evaluation must also consider whether the model preserves the producer’s intention, whether recipients understand the message, and whether users retain the ability to judge appropriateness independently.

\subsection{Cross-cultural content production and localization}

Yuan et al. \cite{ref26} constructed CanMT from literary fiction across 12 translation directions to test whether models transfer the meanings of culture-specific items (CSIs). Most models’ default translations leaned toward semantic translation. Linguistic and symbolic expressions, including idioms and allusions, were more difficult than geographical and ecological terms. Models sometimes failed to apply relevant cultural knowledge when translating a sentence. Evaluation should therefore examine both lexical reference and the expression’s function in dialogue or narrative. Cultural comprehension difficulties can also occur within a single language. Saha et al. \cite{ref1} found that approximately 83\% of the book reviews in their sample contained at least one element that readers found difficult to understand because of differences in cultural background. GPT-4o’s ability to identify these elements was inconsistent. Localization evaluation could first ask target readers to identify confusing expressions and then test whether model-provided context resolves those specific difficulties.

Writing suggestions may also affect which cultural details authors retain. Agarwal et al. \cite{ref27} recruited 118 participants from India and the United States and randomly assigned them to writing tasks with or without AI suggestions. Compared with the unaided condition, GPT-4o suggestions increased the average cosine similarity between Indian and US participants’ texts (0.54 versus 0.48). Indian participants’ texts became particularly similar to the unaided writing style of US participants. In the Diwali examples reported by Agarwal et al. \cite{ref27}, the AI-assisted essay emphasized sweets, gifts, and family gatherings, whereas the unaided essay gave more detail about the festival’s religious significance and worship rituals. Increased text similarity alone does not prove that cultural identity or author preference changed. The experiment concerns textual outcomes in a specific writing task; longitudinal research is needed to determine whether authors’ long-term expressive habits change. Translation and writing assistance should therefore be assessed for preservation of cultural detail: translation must convey the source meaning, while writing support must avoid changing what authors originally intended to emphasize.

\subsection{Cross-cultural interaction and communication settings}

In cross-cultural content moderation, whether a post is offensive may depend on how readers interpret its sarcasm. Lee et al. \cite{ref2} observed such variation in annotations across countries. Chan et al. \cite{ref28} proposed enhancing moderation models with localized cultural knowledge and evaluated the approach in podcast moderation. Local knowledge may help models provide more contextually appropriate rationales, but reviewer preferences, violation-detection accuracy, and the risk of misclassification across groups should be reported separately.

Group-level preferences cannot be used directly to infer individual intentions. Bagheri Nezhad \cite{ref29} used eye contact in classrooms to illustrate the need to separate observable behavior from inferences about learning states. A teacher may interpret a student’s averted gaze as inattention, while the student may be following a familiar etiquette convention to show respect. A model can prompt teachers to consider alternative interpretations, but the student’s actual intention still needs to be verified with the student.

When a model helps users formulate responses rather than merely interpret others’ behavior, evaluation should distinguish how recipients understand a message from whether users can independently judge when a particular expression is appropriate. Ki et al. \cite{ref30} compared different forms of AI support for English neologisms in a study involving 234 non-native English speakers. Compared with no support, explanations of meaning and usage produced the largest improvement in native speakers’ ratings of the communicative competence of messages written by learners. However, learners’ ability to judge whether a word was contextually appropriate was similar across support conditions. Higher ratings for assisted messages do not establish that recipients understood them better or that learners could independently judge appropriate usage.

As users provide additional background, models should update their suggestions accordingly. CultureConverse \cite{ref31} covers 58 subgroup identities across ten East and Southeast Asian regions and uses simulated multi-turn conversations to test whether models infer cultural constraints from incomplete information. Such evaluations control dialogue conditions and reveal whether models update their judgments as new information arrives. However, simulated participants are not equivalent to real users; the applicability of advice to particular interlocutors requires validation in real interactions.

\section{Research challenges and future directions}

\subsection{Cultural representativeness and evaluation fairness}

Existing cross-cultural evaluations often overlook diversity within cultural groups. Alkhamissi et al. \cite{ref32} analyzed 20 cultural benchmarks and found that some studies use countries or languages as direct proxies for culture, neglecting regional, ethnic, religious, and socioeconomic differences within groups. Culture is not a static label with clear boundaries; it changes through history, institutions, migration, and everyday interaction. Although CulturalBench covers 45 regions, finer-grained group matching remains constrained by recruitment \cite{ref14}. Expanding country coverage therefore does not necessarily ensure adequate cultural representation.

The granularity of group definitions must be balanced against sample representativeness. Jian et al. \cite{ref4} further divided respondents in each country by pairwise combinations of gender, age, education, and income, retaining only subgroups with more than ten participants. This reduces instability from very small samples but may exclude smaller populations. Future studies should broaden recruitment channels, involve local communities, report uncertainty intervals, and supplement samples for underrepresented groups, making the trade-off between statistical reliability and group visibility transparent. Group coverage also affects judgments about adaptation. In Singapore, Tan et al. \cite{ref19} found that fine-tuning improved average performance but widened subgroup gaps under a response-distance metric. Researchers should report both average and subgroup performance before and after interventions.

\subsection{Annotating and representing cultural disagreement}

Majority judgments are convenient reference answers, but they compress within-group disagreement. In PACT, Borah et al. \cite{ref5} found that participants showed the lowest consensus when judging scenarios occurring in their own country. People familiar with local norms may still disagree about whether an exception is acceptable. Lee et al. \cite{ref2} found that only 56.2\% of posts in CREHate received consistent country-level labels across five countries; some disagreements arose from different interpretations of sarcasm. Recording rationales can help distinguish contextual misunderstandings from differences in values or positions.

Annotation disagreement may result from missing contextual information or reflect genuine value trade-offs. For example, annotators may assume different rules if a scenario does not state whether a host requires guests to remove their shoes. Even when the host’s request is explicit, annotators may disagree about whether a guest’s physical condition constitutes an exception. The first type of disagreement can be reduced by adding context; the second should be retained with the reasons for each judgment. Annotation procedures should distinguish ambiguity that can be resolved by adding facts from disagreement that should be preserved as cultural plurality. Evaluation can report majority-answer agreement, distributional differences, and model confidence together. For personal advice, reviewers should also examine whether the model explains the convention behind a recommendation, identifies personal needs that may justify exceptions, and asks for clarification when information is insufficient rather than inferring preferences from nationality or language alone.

\subsection{Multimodal evidence and validation in real-world settings}

Existing video benchmarks test whether models locate key clips, recognize actions, and cite supporting evidence \cite{ref6,ref13,ref22}. Yet accurately describing an action does not establish understanding of communicative intent. When dialogue, intonation, facial expressions, and actions convey inconsistent information, future evaluations should examine which cues support the model’s interpretation, whether it considers interpersonal relationships, and whether the surrounding conversation supports its explanation. The classroom eye-contact example illustrates the risk of inferring mental states from observable behavior alone \cite{ref29}. If teachers and students interpret eye-contact etiquette differently, treating the teacher’s judgment as the sole standard may mistake an interpretation aligned with the teacher’s expectations for the student’s actual intention. Future work could compare model interpretations with both parties’ accounts and test whether models recognize divergent understandings and preserve multiple interpretations when evidence is insufficient.

For communication-support tools, researchers should distinguish the effect of a single interaction from changes in users’ independent judgment. Simulated dialogue can test whether a model updates advice as background information is added \cite{ref31}. Ki et al. \cite{ref30} distinguished ratings of assisted messages from learners’ own judgments of appropriate usage. Future studies could test what recipients actually understood, whether misunderstandings required clarification, and how well users judged similar expressions after support was withdrawn. Content generation also requires audience feedback. Writing assistance may downplay the religious context of a festival \cite{ref27}, while generated videos may misrepresent ritual sequences or multimodal cues \cite{ref23}. Audiences familiar with a festival may fill in omitted information, whereas others may misunderstand its meaning. Comparing audience interpretations across cultural backgrounds with the original author’s intention can identify details that should not be omitted in cross-cultural communication.

\subsection{From static cultural labels to dynamic, negotiable communicative support}

Culture cannot be determined once and for all by nationality or language \cite{ref32}. Individuals may participate in multiple regional, professional, generational, and online communities, and their expressions may change with interlocutors, relationships, and situations. Future datasets should move beyond static country–label pairings and record self-identification, contextual variables, and communicative practices. Where possible, relevant communities should participate in task design, interpretation, and error correction, and studies should report when data were collected and the scope to which they apply.

Model design should also move from one-way inference toward interactive clarification. When cultural cues are insufficient, group norms may conflict with personal preferences \cite{ref5}, or several interpretations are plausible, systems should express uncertainty, ask only necessary clarifying questions, and allow users to correct assumptions about their cultural backgrounds. Multi-turn real-world interaction can test whether models update interpretations based on new information, whether they ask excessive questions, and whether users feel respected and retain expressive autonomy.

The goal of cultural adaptation should not be to make all users communicate in similar ways, but to improve mutual understanding without erasing differences. Future research could establish a continuous evaluation framework linking model capability, communicative process, and communication outcomes. At the model level, measures could include evidence localization, distributional calibration, and uncertainty expression. At the process level, they could include clarification, explanation, and communicative repair. At the outcome level, they could include preservation of original intent, recipient comprehension, trust, and users’ independent judgment. Longitudinal studies could further examine whether repeated use of AI suggestions changes individuals’ expressive styles and cultural practices.

\section{Conclusion}

Evidence from surveys, scenario-based tasks, and video evaluations shows that the meaning of a cultural-alignment score depends on whose responses are used as the reference, what background information is provided to the model, and whether the basis of its judgment is examined. A model may predict the majority choice while underestimating disagreement within a group; it may recognize cultural facts yet misinterpret behavior when interpersonal relationships, interactional goals, and nonverbal cues matter. Cultural knowledge, contextual interpretation, normative judgment, and communicative adaptation should therefore be evaluated as related but non-substitutable capabilities.

Cultural prompts, data augmentation, and fine-tuning can change model responses, but the meaning of such changes depends on the evaluation target. For group simulation, studies should report average performance, full response distributions, and between-group disparities. For specific interactions, models should explain the conditions underlying their recommendations, distinguish group conventions from individual preferences, and seek clarification when key information is missing. Intervention studies should not report average-score gains alone; they should also examine whether performance declines for minority groups, cultural expression becomes homogenized, or users’ autonomous judgment fails to improve.

The real-world effects of cross-cultural communication must ultimately be validated by both communication partners. For authors, adapted content should preserve original communicative intentions and meaningful cultural details. For readers, added context should clarify key meanings rather than replace their judgment with a cultural script assumed by the model. Comparing producer intentions, recipient understanding, and model evaluation results is necessary to determine whether improvements observed in test settings transfer to authentic communication.

\FloatBarrier
\begingroup
\small
\bibliographystyle{reviewrefs}
\bibliography{references}

@inproceedings{ref1,
  author       = {SAHA, S. and PANDEY, S. K. and GUPTA, H. and others},
  year         = {2025},
  title        = {Reading between the lines: Can LLMs identify cross-cultural communication gaps?},
  booktitle    = {Proceedings of NAACL-HLT 2025},
  pages        = {8043–8067},
  url          = {https://aclanthology.org/2025.naacl-long.409/}
}

@inproceedings{ref2,
  author       = {LEE, N. and JUNG, C. and MYUNG, J. and others},
  year         = {2024},
  title        = {Exploring cross-cultural differences in English hate speech annotations: From dataset construction to analysis},
  booktitle    = {Proceedings of NAACL-HLT 2024},
  pages        = {4205–4224},
  url          = {https://aclanthology.org/2024.naacl-long.236/}
}

@inproceedings{ref3,
  author       = {WANG, Y. and ZHU, Y. and SANG, J.},
  year         = {2026},
  title        = {Reasoning shapes alignment: Investigating cultural alignment in large reasoning models with cultural norms},
  booktitle    = {Proceedings of AAAI 2026},
  pages        = {17814–17822},
  url          = {https://doi.org/10.1609/aaai.v40i21.38839}
}

@article{ref4,
  author       = {JIAN, X. and MOU, X. and GONG, D. and others},
  year         = {2026},
  title        = {Representational equality in cross-country value simulation: A systematic analysis of large language models},
  journal      = {Computational Linguistics},
  url          = {https://doi.org/10.1162/COLI.a.648}
}

@inproceedings{ref5,
  author       = {BORAH, A. and AUGENSTEIN, I. and MIHALCEA, R.},
  year         = {2026},
  title        = {Whose norms? Disentangling cultural and personal alignment in large language models},
  booktitle    = {Proceedings of EMNLP 2026},
  pages        = {20742–20782},
  url          = {https://aclanthology.org/2026.emnlp-main.901/}
}

@inproceedings{ref6,
  author       = {VARIMALLA, N. R. and XU, Y. and WANG, M. F. and others},
  year         = {2026},
  title        = {VideoNorms: Benchmarking socio-cultural norm understanding of video language models},
  booktitle    = {Findings of IJCNLP-AACL 2026},
  pages        = {4887–4915},
  url          = {https://aclanthology.org/2026.findings-aacl.249/}
}

@article{ref7,
  author       = {DEARDORFF, D. K.},
  year         = {2006},
  title        = {Identification and assessment of intercultural competence as a student outcome of internationalization},
  journal      = {Journal of Studies in International Education},
  volume       = {10},
  number       = {3},
  pages        = {241–266},
  url          = {https://doi.org/10.1177/1028315306287002}
}

@book{ref8,
  editor       = {SPENCER-OATEY, H.},
  year         = {2008},
  title        = {Culturally speaking: Culture, communication and politeness theory (2nd ed.)},
  publisher    = {Continuum}
}

@inproceedings{ref9,
  author       = {RAO, A. and YERUKOLA, A. and SHAH, V. and others},
  year         = {2025},
  title        = {NormAd: A framework for measuring the cultural adaptability of large language models},
  booktitle    = {Proceedings of NAACL-HLT 2025},
  pages        = {2373–2403}
}

@inproceedings{ref10,
  author       = {ADILAZUARDA, M. F. and LIU, C. C. and GUREVYCH, I. and others},
  year         = {2025},
  title        = {From surveys to narratives: Rethinking cultural value adaptation in LLMs},
  booktitle    = {Proceedings of EMNLP 2025},
  pages        = {18052–18079},
  url          = {https://aclanthology.org/2025.emnlp-main.912/}
}

@inproceedings{ref11,
  author       = {KABIR, M. and AHMED, T. and RAHMAN, M. M. and others},
  year         = {2026},
  title        = {XCR-Bench: Benchmarking cross-cultural reasoning in LLMs via culture-specific items and Hall’s triad},
  booktitle    = {Proceedings of EMNLP 2026},
  pages        = {17179–17209},
  url          = {https://aclanthology.org/2026.emnlp-main.741/}
}

@inproceedings{ref12,
  author       = {DAI, C. and SHEN, Y. and GAO, Z. and others},
  year         = {2026},
  title        = {Tears or cheers? Benchmarking LLMs via culturally elicited distinct affective responses},
  booktitle    = {Proceedings of ACL 2026},
  pages        = {38171–38196},
  url          = {https://aclanthology.org/2026.acl-long.1769/}
}

@inproceedings{ref13,
  author       = {SATAR, B. and MA, Z. and YU-TONG, C. and others},
  year         = {2026},
  title        = {Cultural moment benchmark: Evaluating video cultural reasoning and grounding in Southeast Asia},
  booktitle    = {Proceedings of EMNLP 2026},
  pages        = {43574–43607},
  url          = {https://aclanthology.org/2026.emnlp-main.1913/}
}

@inproceedings{ref14,
  author       = {CHIU, Y. Y. and JIANG, L. and LIN, B. Y. and others},
  year         = {2025},
  title        = {CulturalBench: A Robust, Diverse, and Challenging Cultural Benchmark by Human-AI CulturalTeaming},
  booktitle    = {Proceedings of ACL 2025},
  pages        = {25663–25701},
  url          = {https://aclanthology.org/2025.acl-long.1247/}
}

@inproceedings{ref15,
  author       = {BELAY, T. D. and AHMED, A. H. and GRISSOM, II, A. and others},
  year         = {2025},
  title        = {CuLEmo: Cultural lenses on emotion—benchmarking LLMs for cross-cultural emotion understanding},
  booktitle    = {Proceedings of ACL 2025},
  pages        = {18894–18909}
}

@inproceedings{ref16,
  author       = {MASOUD, R. I. and LIU, Z. and FERIANC, M. and others},
  year         = {2025},
  title        = {Cultural alignment in large language models: An explanatory analysis based on Hofstede’s cultural dimensions},
  booktitle    = {Proceedings of COLING 2025},
  pages        = {8474–8503},
  url          = {https://aclanthology.org/2025.coling-main.567/}
}

@article{ref17,
  author       = {MESSNER, W. and GREENE, T. and MATALONE, J.},
  year         = {2025},
  title        = {From bytes to biases: Investigating the cultural self-perception of large language models},
  journal      = {Journal of Public Policy \& Marketing},
  volume       = {44},
  number       = {3},
  pages        = {370–391},
  url          = {https://doi.org/10.1177/07439156251319788}
}

@inproceedings{ref18,
  author       = {WANG, Y. and ZHU, Y. and KONG, C. and others},
  year         = {2024},
  title        = {CDEval: A benchmark for measuring the cultural dimensions of large language models},
  booktitle    = {Proceedings of the 2nd Workshop on Cross-Cultural Considerations in NLP},
  pages        = {1–16},
  url          = {https://doi.org/10.18653/v1/2024.c3nlp-1.1}
}

@inproceedings{ref19,
  author       = {TAN, B. C. Z. and LIU, Z. and YI, X. and others},
  year         = {2026},
  title        = {Can persona-prompted LLMs emulate subgroup values? An empirical analysis of generalisability and fairness in cultural alignment},
  booktitle    = {Proceedings of ACL 2026},
  pages        = {24571–24590},
  url          = {https://aclanthology.org/2026.acl-long.1127/}
}

@article{ref20,
  author       = {BULTÉ, B. and {RIGOUTS TERRYN}, A.},
  year         = {2026},
  title        = {LLMs and cultural values: The impact of prompt language and explicit cultural framing},
  journal      = {Computational Linguistics},
  volume       = {52},
  number       = {2},
  pages        = {407–494},
  url          = {https://doi.org/10.1162/coli.a.583}
}

@misc{ref21,
  author       = {KUCUK, E. E. and KOCYIGIT, M. Y.},
  year         = {2023},
  title        = {Western, religious or spiritual: An evaluation of moral justification in large language models},
  howpublished = {arXiv:2311.07792}
}

@inproceedings{ref22,
  author       = {SINGH, D. and NAGRANI, A. and MANIKANTAN, K. and others},
  year         = {2026},
  title        = {CURVE: A benchmark for cultural and multilingual long video reasoning},
  booktitle    = {Proceedings of CVPR 2026},
  pages        = {32860–32871}
}

@inproceedings{ref23,
  author       = {HAN, X. and SU, Y. and DENG, Y. and others},
  year         = {2026},
  title        = {CultureVidBench: Benchmarking cultural understanding in text-to-video generation},
  booktitle    = {Proceedings of EMNLP 2026},
  pages        = {49814–49832},
  url          = {https://aclanthology.org/2026.emnlp-main.2191/}
}

@article{ref24,
  author       = {TAO, Y. and VIBERG, O. and BAKER, R. S. and others},
  year         = {2024},
  title        = {Cultural bias and cultural alignment of large language models},
  journal      = {PNAS Nexus},
  volume       = {3},
  number       = {9},
  pages        = {pgae346},
  url          = {https://doi.org/10.1093/pnasnexus/pgae346}
}

@inproceedings{ref25,
  author       = {LI, C. and TENEY, D. and YANG, L. and others},
  year         = {2024},
  title        = {CulturePark: Boosting cross-cultural understanding in large language models},
  booktitle    = {Advances in Neural Information Processing Systems},
  volume       = {37},
  pages        = {65183–65216}
}

@inproceedings{ref26,
  author       = {YUAN, Z. and YE, Y. and FENG, X. and others},
  year         = {2026},
  title        = {Culture-aware machine translation in large language models: Benchmarking and investigation},
  booktitle    = {Proceedings of ACL 2026},
  pages        = {29636–29661}
}

@inproceedings{ref27,
  author       = {AGARWAL, D. and NAAMAN, M. and VASHISTHA, A.},
  year         = {2025},
  title        = {AI suggestions homogenize writing toward western styles and diminish cultural nuances},
  booktitle    = {Proceedings of CHI 2025, Article 1117},
  pages        = {1–21},
  url          = {https://doi.org/10.1145/3706598.3713564}
}

@misc{ref28,
  author       = {CHAN, A. J. and {REDONDO GARCÍA}, J. L. and SILVESTRI, F. and others},
  year         = {2023},
  title        = {Enhancing content moderation with culturally-aware models},
  howpublished = {arXiv:2312.02401v2 (revised 2024)}
}

@inproceedings{ref29,
  author       = {{BAGHERI NEZHAD}, S.},
  year         = {2026},
  title        = {Signals are not states: Neuro-symbolic safeguards for culturally aware classroom AI},
  booktitle    = {Proceedings of the 1st Workshop on Stereotypes Across Cultures in Language Technologies},
  pages        = {88–100}
}

@inproceedings{ref30,
  author       = {KI, D. and HOU, Y. and RUDINGER, R. and others},
  year         = {2026},
  title        = {Reheat nachos for dinner? Evaluating AI support for cross-cultural communication of neologisms},
  booktitle    = {Findings of ACL 2026},
  pages        = {26325–26362},
  url          = {https://aclanthology.org/2026.findings-acl.1312/}
}

@inproceedings{ref31,
  author       = {TAN, B. C. Z. and ZHENG, W. and DOAN, T. T. and others},
  year         = {2026},
  title        = {CultureConverse: A multilingual multi-turn simulation harness for culturally grounded assistance in East and Southeast Asia},
  booktitle    = {Proceedings of EMNLP 2026},
  pages        = {22497–22550},
  url          = {https://aclanthology.org/2026.emnlp-main.976/}
}

@inproceedings{ref32,
  author       = {ALKHAMISSI, M. and XIAO, Y. and ALKHAMISSI, B. and others},
  year         = {2026},
  title        = {Hire your anthropologist! Rethinking culture benchmarks through an anthropological lens},
  booktitle    = {Findings of EACL 2026},
  pages        = {1218–1235}
}
\endgroup
\end{document}